\documentclass{article}
\usepackage[T1]{fontenc}
\usepackage{xcolor}
\usepackage[preprint]{corl_2026}
\usepackage{amsmath,amssymb,booktabs,tabularx,longtable,array}
\usepackage{graphicx,enumitem,tikz,xurl}
\usetikzlibrary{arrows.meta,positioning}
\newcolumntype{Y}{>{\raggedright\arraybackslash}X}
\newcolumntype{P}[1]{>{\raggedright\arraybackslash}p{#1}}
\newcolumntype{C}[1]{>{\centering\arraybackslash}p{#1}}
\newcommand{\cmark}{\ensuremath{\checkmark}}
\newcommand{\xmark}{\ensuremath{\times}}
\newcommand{\pmark}{\ensuremath{\circ}}

\newcommand{\model}{Qwen3.8-27B}
\title{Fast Monitor, Slow Agent: Learning Phase-Aware Monitors for Robot Code Policies via Dynamically Stratified GRPO}
\author{%
  {\normalfont\large Chen Chen$^{1,*}$\quad Jiawei An$^{2,*}$\quad Jun Ma$^{1}$\quad Jinming Ma$^{3,\dagger}$\quad Haiyi Liu$^{1}$}\\[1pt]
  {\normalfont\large Shiyi Chen$^{1}$\quad Haiyan Mao$^{1}$\quad Chun Zhang$^{1,\ddagger}$\quad Minglei Li$^{3,\ddagger}$}\\[3pt]
  {\normalfont $^{1}$Tsinghua University\qquad $^{2}$Beihang University\qquad $^{3}$Simple AI}\\[1pt]
  {\normalfont\small $^{*}$Equal contribution\quad
    \href{mailto:chenchen26@mails.tsinghua.edu.cn}{\textcolor{black}{chenchen26@mails.tsinghua.edu.cn}}\quad
    \href{mailto:anjiawei@buaa.edu.cn}{\textcolor{black}{anjiawei@buaa.edu.cn}}}\\[1pt]
  {\normalfont\small $^{\dagger}$Project Leader\qquad $^{\ddagger}$Corresponding authors\quad
    \href{mailto:zhangchun@tsinghua.edu.cn}{\textcolor{black}{zhangchun@tsinghua.edu.cn}}\quad
    \href{mailto:liminglei@simpleai.tech}{\textcolor{black}{liminglei@simpleai.tech}}}\\[-20pt]%
}

\hypersetup{
  pdfauthor={Chen Chen, Jiawei An, Jun Ma, Jinming Ma, Haiyi Liu, Shiyi Chen, Haiyan Mao, Chun Zhang, Minglei Li},
  pdfsubject={}
}

\begin{document}
\maketitle

\begin{abstract}

Vision-language models (VLMs) are increasingly used to generate robot control programs from natural language instructions and visual observations. In Code as Policies (CaP), a program can advance even when an action fails, yet asking the agent to verify every step can slow execution.
We present Fast Monitor, Slow Agent (FMSA), which learns when to interrupt a robot code policy for review. The monitor applies phase-specific rules and requests a pause if execution deviates from the plan. The CaP agent then decides whether to resume, revise the code, or terminate the task.
We train the monitor with dynamically stratified Group Relative Policy Optimization (GRPO). Periodic reassessment prioritizes video windows that elicit decision or formatting errors.
We test \mbox{Qwen3.5-9B} offline on 607 video windows from 20 simulated pick-and-place trials, scoring each response separately. Fine-tuning raises intervention recall from 19.82\% to 96.40\% and lowers the false-positive rate from 3.77\% to 0.26\%. On 35 trials with unseen objects and scene layouts, recall reaches 98.31\% at a 2.80\% false-positive rate.
In a closed-loop ASPIRE simulation, a 27B monitor flags a placement error. The agent revises the code, and the robot completes the task without a reset.

\end{abstract}

\begin{figure}[htbp]

  \centering
  \includegraphics[width=0.87\linewidth]{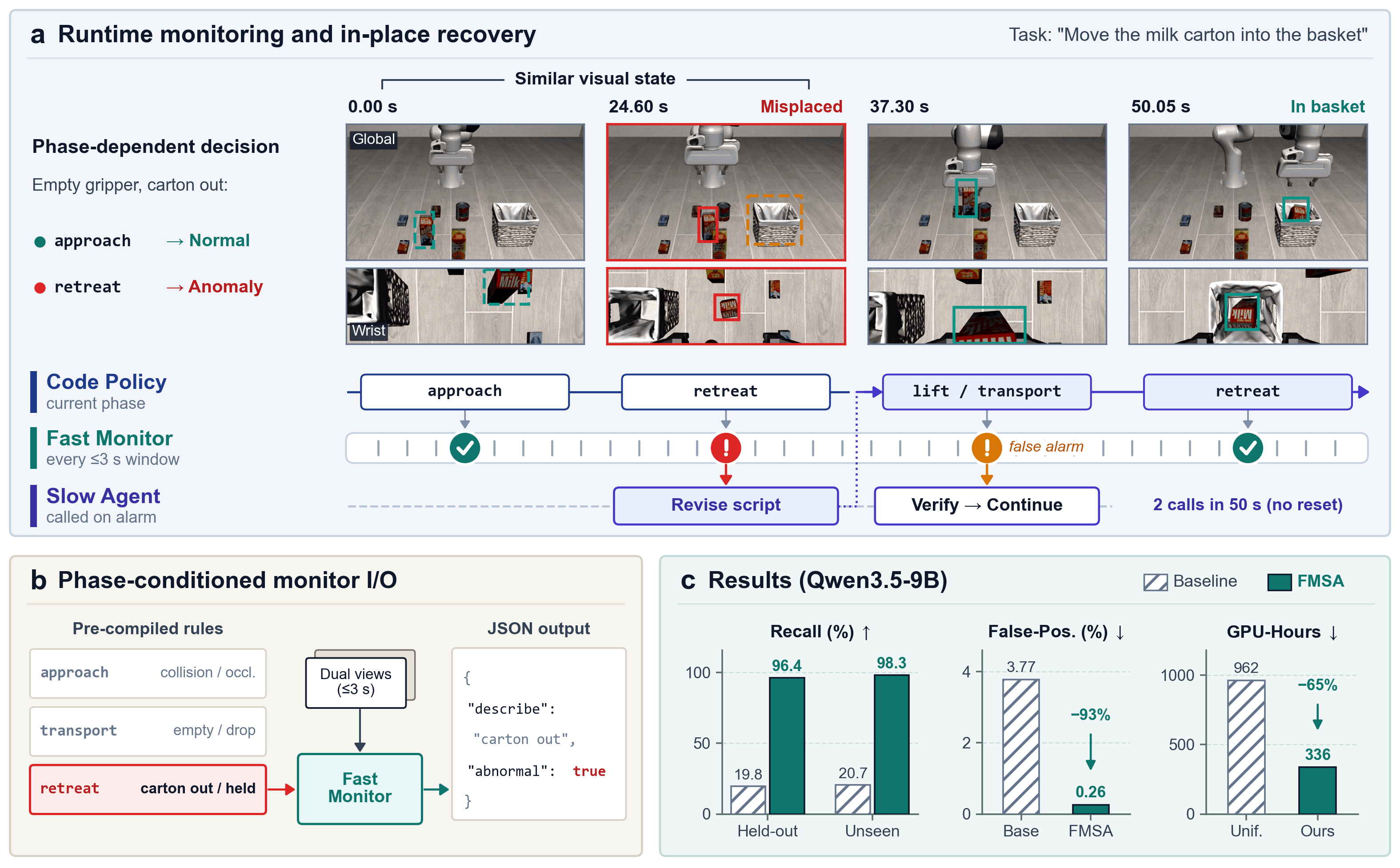}
  \caption{\textbf{Overview of FMSA.}
    (a) The Agent corrects a placement error and dismisses a later false alarm.
    (b) Phase rules and dual-view video guide the monitor's decision.
    (c) Hatched bars mark the Qwen3.5-9B base model for detection and uniform sampling for GPU-hours.}
  \label{fig:overview}

\end{figure}

\section{Introduction}
\label{sec:intro}
Vision-language models (VLMs) can turn natural language instructions and images of a scene into robot control programs~\cite{hexashell}. In Code as Policies (CaP)~\cite{cap}, an agent builds these programs from perception and control primitives. A command can be run to completion even when the physical action fails. For example, a robot asked to place a milk carton in a basket may close its gripper beside the carton and still proceed to the transport phase, i.e., a missed grasp.

To detect errors during execution, DoReMi~\cite{doremi} uses a VLM to check natural language constraints, whereas Code-as-Monitor~\cite{cam} generates code to check spatial and temporal constraints. Lai et al.~\cite{xharness} evaluate a strategy that calls a VLM when a program stalls or reports an error. However, the program may continue running even after a missed grasp, while asking the CaP agent to verify every action can slow execution.

When should a visual monitor ask the CaP agent to intervene? In the first two snapshots of Figure~\ref{fig:overview}(a), the gripper is empty and the carton is outside the basket. This is expected during approach. Once the robot has released the carton and begun to retreat, the same arrangement indicates a placement error.

We propose Fast Monitor, Slow Agent (FMSA). Before execution, the CaP agent marks each program phase and defines its intervention rules. In Figure~\ref{fig:overview}(b), the monitor receives the active rules and up to three seconds of synchronized video from the global and wrist cameras. It returns a brief description and a Boolean intervention decision. If the monitor detects a deviation from the plan, it requests a pause. The agent compares the video that triggered the alert with the latest observations at the pause. It then decides whether to resume execution, revise the remaining code, or terminate the task.

We train the monitor with Group Relative Policy Optimization (GRPO)~\cite{grpo}, keeping the CaP agent fixed. GRPO compares rewards across responses to the same video window. For windows the monitor already handles well, repeated sampling can yield identical rewards and provide no learning signal~\cite{dapo}. We use dynamically stratified sampling to focus on windows that still yield errors. We periodically sample three responses per training window. Windows with at least one incorrect decision or formatting error receive twice the sampling weight of the others until the next assessment.

We evaluate the monitor offline on 607 video windows from 20 held-out simulated pick-and-place trials, scoring each response separately. As shown in Figure~\ref{fig:overview}(c), fine-tuning Qwen3.5-9B increases intervention recall from 19.82\% to 96.40\% and reduces the false-positive rate from 3.77\% to 0.26\%. On the separate generalization set, recall rises from 20.72\% to 98.31\%. The dynamically stratified run uses 65.1\% fewer GPU-hours than the uniform-sampling run. In a separate closed-loop simulation with ASPIRE~\cite{aspire}, a 27B monitor alerts the agent twice. The agent first revises the code to retrieve a misplaced carton. At the second pause, it confirms that the gripper is holding the carton and resumes execution. The robot completes the task without a reset.

Our main contributions are as follows:
\begin{enumerate}[beginpenalty=10000]
\item \textbf{Phase-aware visual monitoring.} We pair each video window with the rules for its program phase. Annotators and the monitor use the same frames and prompts to judge whether intervention is needed.
\item \textbf{Dynamically stratified GRPO.} We score each response by checking its intervention decision and output format. Periodic reassessment gives priority to windows that elicit false alarms, missed interventions, or formatting errors.
\item \textbf{Recovery from the current state.} We integrate the monitor with ASPIRE so the agent can revise the remaining code without resetting the scene. Tracking program versions prevents delayed alerts from interrupting a revised program.
\end{enumerate}

\section{Related Work}
\label{sec:related}
This section reviews related work in terms of policy coupling, sources of phase semantics, online causal constraints, and post-training protocols. Table~\ref{tab:related} provides a structured comparison.

\subsection{Code Policies and Program Execution Monitoring}
Code as Policies generates robot control programs using language models~\cite{cap}. ASPIRE extends this approach with multimodal execution traces for failure diagnosis, code repair, and skill accumulation~\cite{aspire}. Existing methods incorporate execution feedback into planning~\cite{inner_monologue}, embed assertions and recovery branches in programs~\cite{progprompt}, or analyze execution logs for post-hoc correction~\cite{reflect}. DoReMi verifies natural-language constraints using VLMs~\cite{doremi}, while Code-as-Monitor generates geometric constraint checks~\cite{cam}. FMSA integrates script-defined phase semantics with causal dual-view windows and deployment-aligned post-training, enabling intervention and script revision within the same execution from the current physical state.

\subsection{Policy-Coupled Monitoring and Policy-Agnostic Visual Monitoring}
Monitoring methods for VLAs and diffusion policies exploit hidden states, distribution shifts, and uncertainty~\cite{safe,vlatug,safecast,vlascope,insight,sentryvla}, combine action consistency with visual progress checks~\cite{sentinel}, or predict future risks using action-conditioned models~\cite{momo,siriusfleet,reap}. HIL-UMI additionally screens out-of-distribution demonstrations~\cite{hilumi}. These approaches generally rely on policy information unavailable in code policies.

Policy-agnostic methods detect failures from visual observations and task instructions~\cite{successvqa,aha,ifailsense,armor,kite}. Guardian compares multi-view observations before and after actions~\cite{guardian}, ViFailback uses visual symbols to guide correction~\cite{vifailback}, and streaming monitors track execution phases, errors, or task progress~\cite{robomonitor,streamfail,robometer}. FMSA directly binds script-defined phase rules to short windows without cross-window history, enabling phase-dependent interpretation of identical visual states and on-demand Agent intervention.

\subsection{Intervention Evaluation and Post-Training with Verifiable Rewards}
KnowNo calibrates help requests using conformal prediction~\cite{knowno}. OpenVLA-EWS reports frequent online false alarms despite high offline AUROC~\cite{openvla_ews}, while FailBench identifies a success bias under ambiguous visual evidence~\cite{failbench}. These findings motivate joint evaluation of anomaly recall, false-positive rate, and response latency.

GRPO uses within-group relative advantages~\cite{grpo} and has been extended to video and anomaly reasoning~\cite{videor1,vadr1}. DAPO filters zero-variance groups and dynamically resamples~\cite{dapo}, while VADE and curriculum learning studies explore difficulty-based sample selection~\cite{vade,grpo_curriculum}. FMSA combines a three-valued reward with dynamic two-stratum sampling based on three stochastic probes per window, using deployment-aligned, phase-conditioned dual-view windows.

\begin{table}[htbp]
\centering
\caption{Execution monitoring approaches (\cmark{} supported, \pmark{} partially supported, \xmark{} unsupported).}
\label{tab:related}
\footnotesize
\setlength{\tabcolsep}{3.5pt}
\renewcommand{\arraystretch}{1.08}
\begin{tabularx}{\linewidth}{@{}YcccccP{.245\linewidth}@{}}
\toprule
Approach and representative work & I & II & III & IV & V & Triggered response \\
\midrule
\textit{Program assertions and geometric constraints}\newline ProgPrompt~\cite{progprompt}, Code-as-Monitor~\cite{cam} & \cmark & \pmark & \cmark & \xmark & \pmark & Script branching or closed-loop recovery \\
\addlinespace[3pt]
\textit{Planning checks and help-seeking calibration}\newline Inner Monologue~\cite{inner_monologue}, DoReMi~\cite{doremi}, KnowNo~\cite{knowno} & \cmark & \pmark & \cmark & \pmark & \pmark & High-level replanning or human clarification \\
\addlinespace[3pt]
\textit{Neural policy probes and uncertainty}\newline SAFE~\cite{safe}, VLA-Tug~\cite{vlatug}, SentryVLA~\cite{sentryvla}, Sentinel~\cite{sentinel}, OpenVLA-EWS~\cite{openvla_ews} & \xmark & \xmark & \cmark & \pmark & \cmark & Human takeover, emergency stop, or action selection \\
\addlinespace[3pt]
\textit{Action-conditioned prediction and world models}\newline MoMo~\cite{momo}, Sirius-Fleet~\cite{siriusfleet}, ReAP~\cite{reap} & \xmark & \xmark & \cmark & \cmark & \pmark & Teleoperation or risk alerts \\
\addlinespace[3pt]
\textit{Post-hoc attribution, snapshot checks, and visual correction}\newline REFLECT~\cite{reflect}, AHA~\cite{aha}, Guardian~\cite{guardian}, ViFailback~\cite{vifailback} & \cmark & \xmark & \pmark & \pmark & \xmark & Offline attribution or visual correction \\
\addlinespace[3pt]
\textit{Black-box streaming visual or reward monitoring}\newline RoboMonitor~\cite{robomonitor}, STREAM-FAIL~\cite{streamfail}, Robometer~\cite{robometer} & \cmark & \xmark & \cmark & \cmark & \cmark & Recovery policies or alerts \\
\midrule
\textbf{FMSA (ours)}\newline Phase-aware short-window monitoring for code policies & \cmark & \cmark & \cmark & \cmark & \cmark & \textbf{On-demand intervention by a code recovery agent} \\
\bottomrule
\end{tabularx}
\par\smallskip
\begin{minipage}{\linewidth}
\textbf{I} No reliance on hidden states or low-level actions. \quad \textbf{II} Explicit program-phase conditioning.\newline
\textbf{III} Strict online causality. \quad \textbf{IV} Trainable visual discrimination. \quad \textbf{V} False-alarm and latency evaluation.
\end{minipage}
\end{table}

\section{Problem Definition}
\label{sec:problem}
\subsection{Phase-Conditioned Visual Intervention Decisions}
Let $g$ denote the task and $P$ the code policy; at time $t$, the controller is in phase $p(t)$. The $k$th window belongs to phase $p_k$ (whose start time is $b_{p_k}$), with corresponding phase-specific intervention rules $C_{p_k}$. Global and wrist camera observations are denoted by $o_t^{\mathrm g}$ and $o_t^{\mathrm w}$, respectively. The $k$th input is
\begin{equation}
x_k=\left(g,p_k,C_{p_k},\{(o_{t_i}^{\mathrm g},o_{t_i}^{\mathrm w},t_i)\}_{i=1}^{m_k}\right),
\quad b_{p_k}\leq t_i\leq e_k,\quad 1\leq m_k\leq8,
\end{equation}
where $e_k$ is the window end time, and the constraint $b_{p_k}\leq t_i\leq e_k$ ensures that the sampled frames within the window are strictly causal and do not cross phase boundaries. The model receives neither responses from previous windows nor conversation history. Its output is $z_k=(d_k,\hat y_k)$, corresponding to a brief description, describe, and a Boolean value, abnormal.

The reference label $y_k$ indicates whether the task, phase rules, and actual sampled frames provide sufficient visible evidence to require intervention. $y_k=0$ does not guarantee eventual task success, and $y_k=1$ does not imply that an irrecoverable failure has occurred. A phase conveys intent rather than proving successful grasping or placement. The current protocol also defines severe occlusion of the global camera as an intervention condition to trigger timely review when visual observation becomes unreliable.

\subsection{System Objective and Scope}
The system aims to improve task execution reliability under false-alarm, computation, and response budgets. Offline window evaluation measures decision accuracy, false positives on normal inputs, and inference overhead, whereas online closed-loop evaluation focuses on pausing, control handover, and recovery from the current state following an alarm. These evaluation objectives are distinct from the window-level GRPO rewards used during training.

We do not update the parameters of the action policy or the Agent. Vision-language monitoring primarily addresses task semantics and execution deviations, and its sampling and inference latency limits its ability to respond to rapid collisions; low-level motion limits and collision constraints provide the corresponding protection. A ``causal window'' means that the input contains only observations available up to the window end time.

\section{The FMSA Method}
\label{sec:method}
\subsection{Information Flow and Separation of Responsibilities}
\begin{figure}[htbp]
\centering
\includegraphics[width=\linewidth]{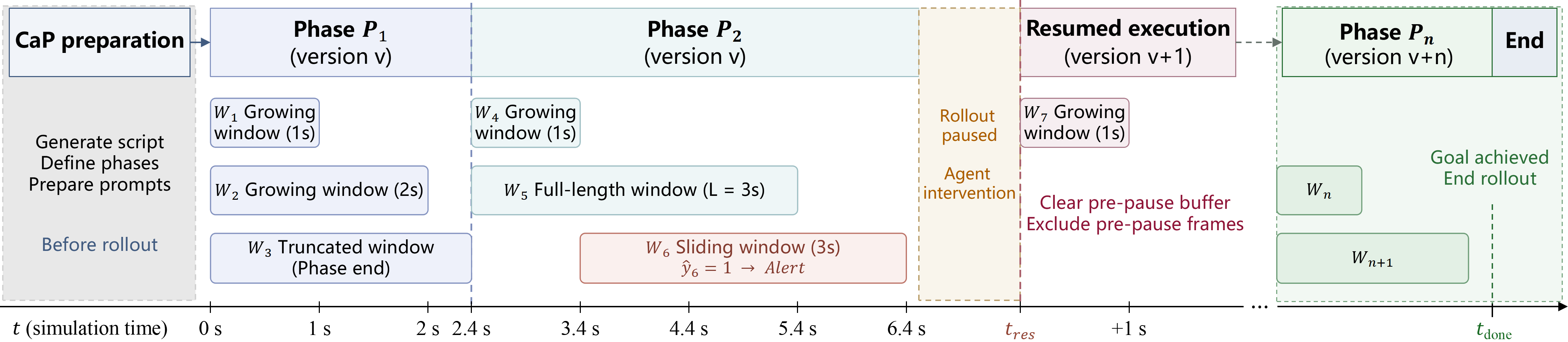}
\caption{\textbf{Monitoring across phase changes and recovery.} The timeline shows selected windows after the Agent prepares the script and prompts. $W_3$ ends at the first phase boundary, and $W_4$ starts a new sequence. An alert on $W_6$ triggers a pause. At $t_{\mathrm{res}}$, execution resumes under version $v+1$. The new window $W_7$ excludes all pre-pause frames. The rollout ends at $t_{\mathrm{done}}$.}
\label{fig:system}
\end{figure}

FMSA connects code generation, visual monitoring, and recovery through the CaP execution interface (Figure~\ref{fig:system}). The Agent prepares the control script and phase-specific prompts before execution. When the monitor raises an alarm based on visual evidence, the Agent assesses the current state, determines how to proceed, and revises the remaining policy if necessary. The runtime manages execution and control handover.

\paragraph{Before execution: preparing the script and phase prompts.}
Given the task, initial scene, and robot interfaces, the Agent generates a program $P$ with explicit phase markers and a prompt mapping $\mathcal Q=\{p\mapsto q_p\}$. Each prompt specifies the task, phase intent, applicable intervention conditions, and JSON output format. Phase markers indicate intended actions rather than successful outcomes. The script and prompt versions are fixed before execution, allowing prompts to be retrieved without additional Agent calls.

\paragraph{During execution: binding observations to phase context.}
The runtime collects synchronized global and wrist views and constructs within-phase short windows. Each request binds sampled frames, timestamps, and the corresponding prompt $q_p$, preserving this association during queuing and asynchronous inference. At phase transitions, a truncated tail window retains the previous phase's prompt, while the new phase starts a separate window sequence. The monitor receives no previous responses and returns a brief description and a Boolean intervention decision.

\paragraph{After an alarm: pausing and recovering.}
The runtime pauses execution at a controllable boundary. The Agent reviews the triggering window and prompt, latest observations, exposed control state, and current script, then chooses to continue, replace the remaining program, or terminate. Execution resumes from the current physical state without resetting the scene. Recovery starts a new execution instance, excluding previous-instance results from subsequent control decisions.

\subsection{Within-Phase Growing Windows}
Let $b_p$ be the phase start time, $L$ the maximum window length, and $\Delta$ the stride. Regular windows are defined as
\begin{equation}
W_k=[\max(b_p,e_k-L),e_k],\qquad L=3\,\mathrm s,\quad\Delta=1\,\mathrm s.
\end{equation}
After a phase begins, growing windows are submitted at the specified stride and slide after reaching the maximum length. If the phase ends at $f_p$ and new observations remain, a tail window $W_p^{\mathrm{end}}=[\max(b_p,f_p-L),f_p]$ is submitted, after which the old phase buffer is cleared. A tail window can overlap earlier windows even when less than one stride has elapsed since the last submission. In Figure~\ref{fig:system}, the first phase ends at 2.4\,s. The tail window $W_3$ covers the full 2.4\,s of that phase, while $W_4$ covers only the first second of the next phase. Phases shorter than one stride can also produce short tail windows. After recovery, the runtime clears the buffer before assembling the first new window.

For each view, at most eight frames are selected deterministically and uniformly at equal temporal intervals, with source frame indices, original timestamps, and hashes saved. Training reuses these fixed sampled frames without resampling.

\subsection{Phase-Dependent Prompts}
\label{sec:design_observations}
Prompts contain the task goal, current phase, phase-specific intervention conditions, and output protocol. Before grasping, they check for collisions and observation failures; during lifting and transport, they check for an empty gripper after grasping, incorrect objects, and failures to hold an object; during release, they check the release location and jamming or compression; and during retreat, they check whether the gripper still holds the object or the released object is visibly outside its intended container. Lack of visibility does not imply absence.

\paragraph{Describing first, then generating the decision.}
We require the monitor to first generate a brief description of visible behavior (\texttt{describe}) and then output the intervention label (\texttt{abnormal}). This ordering is motivated by the autoregressive nature of generation, as the preceding description can provide explicit visual evidence context for the subsequent label prediction. Descriptions should be restricted to visible facts, without treating phase intent as evidence of action success. Errors in descriptions may also propagate to the decision.

\paragraph{Phase-conditioned constraints.}
Whether the same visual state requires intervention depends on execution intent (see Table~\ref{tab:phase} for typical examples). For example, an empty gripper is normal when approaching an object, may be abnormal during post-grasp transport, and may again be normal after release. With a single prompt for the entire task, the model must select applicable conditions from the complete task rules; phase-dependent prompts supply the current phase from the controller and expand only the conditions relevant to that phase. However, phase rules may also directly suggest the answer through text, and incorrect phase signals can lead to misclassification. The current design therefore requires rules to describe visible intervention conditions rather than assert action success or failure.

\begin{table}[htbp]
\caption{Examples of phase-dependent semantic disambiguation based on visible evidence.}
\label{tab:phase}
\small\begin{tabularx}{\linewidth}{P{.17\linewidth}YY}
\toprule Phase & Visible state & Intervention semantics \\
\midrule
Approach & The gripper is empty; grasping has not yet occurred & Does not constitute an anomaly by itself \\
Lift or transport & The gripper is clearly empty and the target remains in its original position & May provide evidence that the object was not successfully held \\
Object transport & The held object clearly does not match the target & May provide evidence of an incorrect object \\
Retreat after release & The gripper is empty and the target is inside the container & Normal state \\
Retreat after release & The gripper is clearly still holding an object & May provide evidence of release failure \\
Any applicable phase & A large area of the global camera view is occluded & Request intervention to restore observation \\
\bottomrule
\end{tabularx}
\end{table}

\subsection{Dynamically Stratified GRPO Based on Verifiable Intervention Labels}
\label{sec:grpo}
\begin{figure}[htbp]
\centering
\includegraphics[width=\linewidth]{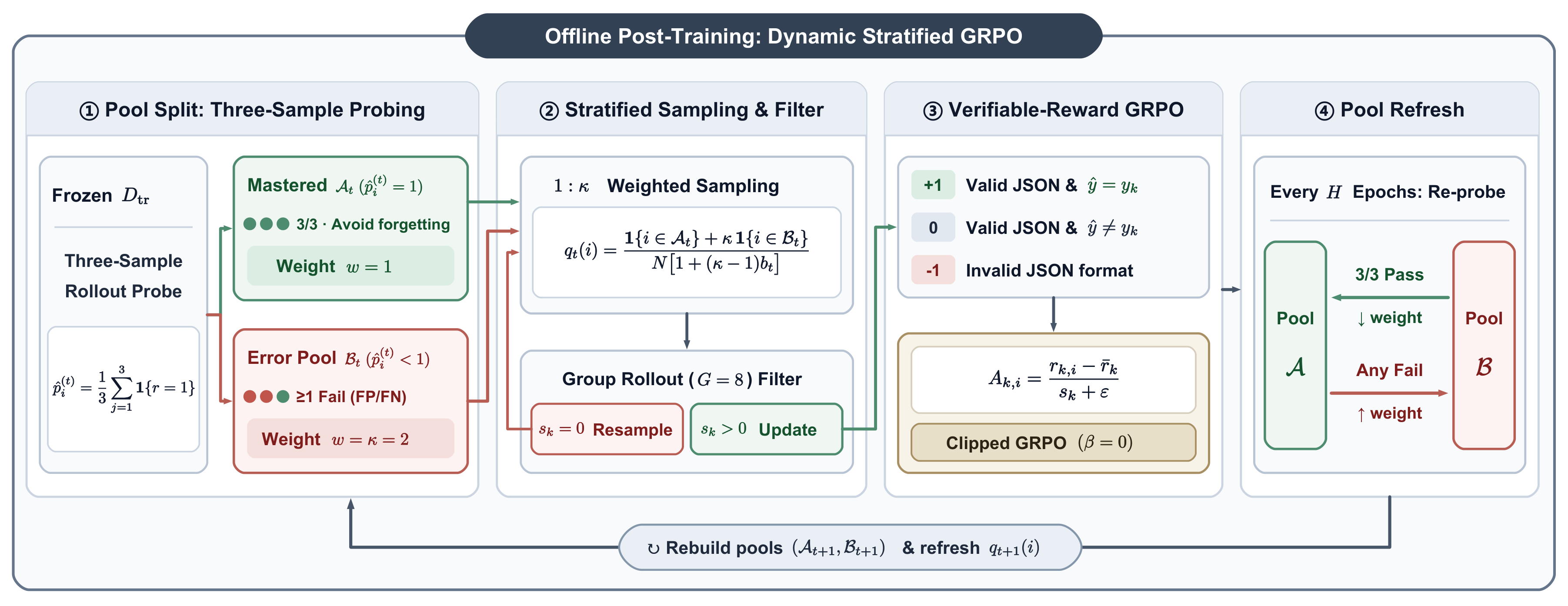}
\caption{\textbf{Dynamically stratified GRPO for offline monitor training.} Pool A contains windows with three valid, correct responses. Any decision or format error places a window in pool B, doubling its sampling weight relative to a window in A. Only groups with nonzero reward variance contribute to GRPO updates. Repeating the probes each sampling epoch allows windows to move between pools.}
\label{fig:grpo_workflow}
\end{figure}

We train the visual monitor directly from a pretrained vision-language model using dynamically stratified GRPO, without task-specific SFT initialization. Figure~\ref{fig:grpo_workflow} shows how we allocate the generation budget. We first sample three responses for each training window to determine its sampling weight. Each time we draw a window for training, we generate eight fresh responses. The group contributes to the update only if its rewards vary.

\paragraph{Training units and verifiable rewards.}
Let $D_{\mathrm{tr}}=\{(x_i,y_i)\}_{i=1}^N$ denote the training windows after splitting, label confirmation, and deduplication. Each $x_i$ contains fixed synchronized frame samples from both views, the task, and the phase prompt, and $y_i$ denotes the corresponding reference intervention label. The model input contains only permitted observations and prompts, while reference labels are supplied separately to the reward function (see Appendix~\ref{app:prompts} for the data format). In this subsection, rollout refers to randomly generating responses for the same fixed video window, without executing the robot or starting a simulation.

For input $x_k$, sample $G$ responses $z_{k,i}$. Let $V(z)$ indicate strict JSON containing exactly a nonempty string describe and a Boolean abnormal, with no duplicate or additional fields. The reward is then
\begin{equation}
r(z,y)=\begin{cases}
-1,&V(z)=0,\\
0,&V(z)=1\text{ and }\hat y\neq y,\\
1,&V(z)=1\text{ and }\hat y=y.
\end{cases}
\label{eq:reward}
\end{equation}
The standard within-group relative advantage is
\begin{equation}
A_{k,i}=\frac{r_{k,i}-\bar r_k}{s_k+\epsilon},\qquad
\bar r_k=\frac1G\sum_i r_{k,i},
\end{equation}
where $\bar r_k$ and $s_k$ are, respectively, the mean and standard deviation of the rewards within the $k$-th window group, which contains $G$ responses, and $\epsilon$ is a numerical stability constant that prevents division by zero. Let the token-level importance sampling ratio be $\rho_{k,i,l}=\pi_\theta(z_{k,i,l}\mid x_k,z_{k,i,<l})/\pi_{\mathrm{old}}(z_{k,i,l}\mid x_k,z_{k,i,<l})$, where $l$ is the token position within the response and $\pi_{\mathrm{old}}$ is the old policy used to generate this batch of responses. The clipped surrogate objective is
\begin{equation}
\mathcal J(\theta)=\mathbb E_k\!\left[\frac1G\sum_i\frac1{|z_{k,i}|}\sum_l
\min\left(\rho_{k,i,l}A_{k,i},\operatorname{clip}(\rho_{k,i,l},1-\eta,1+\eta)A_{k,i}\right)\right]
-\beta\mathcal K(\pi_\theta,\pi_{\mathrm{ref}}).
\end{equation}
This expression uses GRPO's within-group relative advantages and clipped surrogate objective\cite{grpo}, where $\eta$ is the importance sampling ratio clipping parameter and $\mathcal K(\pi_\theta,\pi_{\mathrm{ref}})$ is the KL divergence between the current policy and the reference policy $\pi_{\mathrm{ref}}$. The dynamically stratified protocol sets $G=8$ and $\beta=0$; the expectation over windows is computed under the distribution formed by actual candidate sampling and group filtering.

\paragraph{Initializing window difficulty through inference.}
Before the first update, the current model weights are held fixed, and responses are generated for each training window using three different random seeds, with the same temperature, inputs, and reward checker as in training. Success is defined as a valid format and a correct intervention label, i.e., $r=1$. At assessment $\tau$ (indexed by $t$ in Figure~\ref{fig:grpo_workflow}), we compute
\begin{equation}
\hat p_i^{(\tau)}=\frac{1}{3}\sum_{j=1}^{3}\mathbf1\{r(z_{i,j}^{(\tau)},y_i)=1\},\qquad
\mathcal A_\tau=\{i:\hat p_i^{(\tau)}=1\},\quad
\mathcal B_\tau=\{i:\hat p_i^{(\tau)}<1\}.
\end{equation}
A window enters pool A (labeled \emph{Mastered} in the diagram) if all three probes succeed at the current assessment. A single failed probe places it in pool B. Either pool can contain both normal and abnormal windows. For example, a false alarm on a normal window, a missed intervention on an abnormal window, and an invalid response on either type of window all lead to assignment to pool B.

Pre-evaluation keeps the model weights fixed and is used only to initialize the sampler; the two-pool partition is refreshed periodically during training. Pre-evaluation uses only the training set, and validation and test labels do not participate in stratification.

\paragraph{Dynamically stratified sampling.}
Uniform sampling may waste generation budget on windows that consistently yield identical rewards and thus zero within-group advantages. We assign higher sampling weights to windows in pool B to prioritize observed decision or formatting errors. Only response groups with nonzero reward variance contribute to parameter updates.

Pool A retains a nonzero sampling probability to maintain coverage of candidate inputs and allow windows with no previously exposed errors to participate in training; periodic re-evaluation allows windows to migrate between the two pools. Using finite relative weights rather than sampling only pool B combines correction priorities with overall coverage, while avoiding concentration of the entire budget on extremely difficult windows or windows with label noise.

Let $b_\tau=|\mathcal B_\tau|/N$. Assign each window in $\mathcal A_\tau$ a weight of 1 and each window in $\mathcal B_\tau$ a weight of $\kappa>1$, and sample with replacement:
\begin{equation}
q_\tau(i)=\frac{\mathbf1\{i\in\mathcal A_\tau\}+\kappa\mathbf1\{i\in\mathcal B_\tau\}}
{N[1+(\kappa-1)b_\tau]}.
\label{eq:stratified_sampling}
\end{equation}
When both sets are nonempty, this can equivalently be written as
\begin{equation}
q_\tau=\lambda_\tau U(D_{\mathrm{tr}})+(1-\lambda_\tau)U(\mathcal B_\tau),\qquad
\lambda_\tau=\frac{1}{1+(\kappa-1)b_\tau},\qquad
P_\tau(\mathcal B_\tau)=\frac{\kappa b_\tau}{1-b_\tau+\kappa b_\tau},
\end{equation}
where $U(D_{\mathrm{tr}})$ and $U(\mathcal B_\tau)$ denote the uniform distributions over $D_{\mathrm{tr}}$ and $\mathcal B_\tau$, respectively. We set $\kappa=2$, so the candidate sampling probability of an individual window in pool B is twice that of an individual window in pool A. If either set is empty, sampling reverts to uniform sampling over the full dataset. This formulation automatically changes the mixture coefficient with the proportion of pool B, avoiding the reduction in the sampling share of a large B pool that would result from taking a fixed half from each pool. We intentionally change the training-window distribution and do not apply additional inverse-sampling-probability weights to restore a uniform objective; evaluation still uses the original distribution of the complete held-out set and reports false alarms on normal windows and missed detections on abnormal windows.

\paragraph{Zero-variance group filtering and bounded resampling.}
For each sampled window, the rollout policy generates eight responses. Following DAPO~\cite{dapo}, we discard response groups with zero reward variance while retaining the original windows for future sampling. All responses in nonzero-variance groups (effective groups) are retained. Under the three-valued reward in Eq.~\eqref{eq:reward}, groups containing both $-1$ and $0$ still provide learning signals for format compliance.

Resampling continues until the target number of effective groups or the resampling limit is reached. Updates use all available effective groups, and generation costs include discarded groups and resampling. If no effective groups remain across all devices for an entire gradient-accumulation batch, both the optimizer and learning-rate scheduler steps are skipped to prevent unintended parameter updates from AdamW's momentum and weight decay~\cite{adamw}.

\paragraph{Periodic refreshes and the proportion of effective updates.}
After every $HN$ candidate window groups, the main protocol uses the current model to generate three new sampled responses for each training window and update the two-pool partition, with $H=1$. Parameter updates are paused during re-evaluation, and pool assignments remain unchanged between refreshes; historical responses do not participate in current-policy updates.

Generating $N$ candidate window groups defines one sampling epoch, including repeated sampling, filtered groups, and groups generated during resampling; pre-evaluation with three sampled responses per window and periodic refreshes are counted separately, and their costs are included in total GPU-hours. If the probabilities that pools A and B produce an effective group are $h_A,h_B$, respectively, the proportion of pool B after filtering is
\begin{equation}
P_\tau(\mathcal B_\tau\mid\text{effective})=
\frac{P_\tau(\mathcal B_\tau)h_B}{[1-P_\tau(\mathcal B_\tau)]h_A+P_\tau(\mathcal B_\tau)h_B}.
\end{equation}
The composition of groups after filtering depends on both candidate sampling weights and the probability that each pool produces an effective group. A window remains in the candidate set after its current response group is filtered out.

\paragraph{Relation to existing sampling methods.}
Within-group advantages follow GRPO\cite{grpo}, while zero-variance group filtering and resampling follow DAPO\cite{dapo}. VADE adaptively selects samples through online difficulty estimation\cite{vade}, and related curriculum-learning research discusses the effects of difficulty changing with the policy\cite{grpo_curriculum}. We use three fixed probes, two strata with relative weights, and periodic refreshes to apply these mechanisms to phase-conditioned dual-view intervention windows; compared with VADE's Beta posterior, Thompson sampling, and two-timescale prior decay, this configuration uses discrete strata and fixed refresh intervals.

\subsection{CaP Pausing, Recovery, and Asynchronous Result Management}
The simulation thread has exclusive authority to modify the environment, and the detection thread receives windows through a bounded queue of capacity 2. After an alert, execution pauses before the next environment step, saving joint states, gripper state, pose, and time; the Agent is invoked after canceling or discarding monitoring requests that have not yet been processed.

The Agent receives the triggering observations, the latest dual-camera observations at the pause, the task, the exposed control state, and the current program, and returns a decision to continue, replace, or terminate. Replacement does not reset the environment; after checking the program interface, execution proceeds from the current state. Recovery increments the execution version, using version identifiers to isolate requests from previous executions.

\section{Experiments}
\label{sec:experiments}
This section evaluates FMSA along five dimensions: base-model performance, GRPO parameter-update schemes, sampling protocols, generalization, and closed-loop recovery. Offline experiments use presegmented dual-view video windows with fixed sampled frames without running the simulator; online experiments evaluate the effects of monitoring and recovery on task execution in ASPIRE.

\subsection{Experimental Setup}
\label{sec:experimental_setup}
\paragraph{Simulation environment and execution framework.}
We use a robotic manipulation simulation environment based on LIBERO\cite{libero}, with ASPIRE as the CaP code-policy execution framework, and integrate our visual monitoring and recovery modules. Within this environment, we construct object-to-basket tasks, normal controls, and abnormal scenarios, synchronously collect global and wrist camera observations, and record the phases of the control scripts. Offline evaluation uses fixed video windows extracted from the collected trajectories; closed-loop evaluation performs online detection during simulated execution and resumes execution from the current physical state after intervention.

\paragraph{Datasets and reference labels.}
\label{sec:data}
The model input consists of the task, current phase, phase-specific intervention conditions, and the frames actually sampled. A reference label indicates whether the current window contains sufficient visible evidence to warrant intervention: normal-control windows and pre-injection windows satisfying predefined normality rules are directly labeled as requiring no intervention, whereas post-injection windows are not directly labeled as abnormal based on the video's anomaly category or the fault-injection time; their labels must still be confirmed from visible evidence in the sampled frames of the current window. The data retain synchronized global and wrist observations, phase timelines, and window indices, as detailed in Appendix~\ref{app:data}.

Post-training and the associated comparisons use fixed training, validation, and test splits, summarized in Table~\ref{tab:dataset_summary}. These splits are constructed at the level of independent trajectories or scene families, with normal trajectories and their perturbed variants assigned to the same split.
\begin{table}[htbp]
\caption{Dataset statistics for the unified experiments. Normal and intervention counts refer to windows; trajectories are counted as independent episodes.}
\label{tab:dataset_summary}
\centering\small
\begin{tabularx}{\linewidth}{Yrrrrr}
\toprule Split & Tasks & Trajectories & Windows & Normal & Intervention \\
\midrule
Training & 17 & 78 & 2,813 & 1,798 & 1,015 \\
Validation & 17 & 21 & 599 & 379 & 220 \\
Independent test & 17 & 20 & 607 & 385 & 222 \\
Generalization test & 5 & 35 & 1,606 & 1,191 & 415 \\
\bottomrule
\end{tabularx}
\end{table}

\paragraph{Models and input configuration.}
The base-model comparison includes five models: Mage-VL\cite{magevl}, Guardian-vanilla\cite{guardian}, Qwen3.5-4B, Qwen3.5-9B, and \model{}. Post-training comparisons use Qwen3.5-9B and \model{} as base models, without task-specific SFT initialization, and compare full fine-tuning with GRPO against GRPO with LoRA (LoRA-GRPO)\cite{lora}. Both configurations use the same reward interface but differ in parameterization and the set of trainable modules; trainable modules and frozen components are specified in Appendix~\ref{app:implementation}. All models receive the same window intervals and task and phase semantics, while visual data are organized according to each model's native interface. Prompts and output-parsing protocols are provided in Appendix~\ref{app:prompts}.

The unified offline quantitative evaluation uses within-phase windows of at most 3 seconds, with at most eight frames per view and no previous responses. For each window, input frame indices and prompts are fixed, and eight responses are independently sampled at a temperature of $0.9$; each response is counted separately rather than combined by voting into a single window-level prediction. Comparisons of sampling configurations hold the base model, full-parameter update scheme, and generation settings fixed while recording differences in candidate sampling, group filtering, batch size, and the fallback strategy when resampling yields too few effective groups. Training and inference details are provided in Appendix~\ref{app:implementation}.

\paragraph{Evaluation metrics.}
Offline evaluation scores eight independently sampled responses per fixed window separately, preserving the original class distribution. We report accuracy, anomaly recall, anomaly precision, and false-positive rate under relaxed parsing (Appendix~\ref{app:prompts}). Invalid responses count as incorrect but never as positive predictions. The base-model comparison additionally reports valid-decision and strict JSON compliance rates. Inference efficiency is measured by mean generation time per response, and training costs by total A800 GPU-hours, including difficulty estimation, periodic reassessment, resampling, and validation. An ASPIRE simulation demonstrates closed-loop pausing, control handover, and recovery from the current physical state.

\subsection{Comparison of Base Monitoring Models}
\label{sec:base_models}
All five models, without fine-tuning on this task, completed offline inference on all fixed video windows in Table~\ref{tab:dataset_summary}. Decision metrics after relaxed parsing and the strict JSON compliance rate of the raw outputs are computed from the same set of model responses. Relaxed parsing allows Markdown code fences to be removed and extra fields to be retained, but the parsed JSON object must contain a Boolean \texttt{abnormal} field; responses with a missing field or an incorrect field type remain invalid. Table~\ref{tab:base_models} compares intervention decision performance under this protocol and additionally reports the valid-decision rate under relaxed parsing, strict JSON compliance rate, and mean generation time per response.

\begin{table}[htbp]
\caption{Decision performance and mean generation time per response of the base monitoring models on all windows in Table~\ref{tab:dataset_summary}.}
\label{tab:base_models}
\begingroup
\small
\setlength{\tabcolsep}{3.2pt}
\begin{tabularx}{\linewidth}{@{}P{.20\linewidth}*{7}{>{\centering\arraybackslash}X}@{}}
\toprule Model & Accuracy & Anomaly\newline recall & Anomaly\newline precision & False-\newline positive\newline rate & Valid-\newline decision rate\newline (relaxed\newline parsing) & Strict JSON\newline com\-pliance\newline rate & Mean per-\newline response\newline generation\newline time (s) \\
\midrule
Mage-VL\cite{magevl} & 47.70\% & 9.01\% & 45.54\% & 5.37\% & 73.58\% & 71.62\% & \textbf{1.201} \\
Guardian-vanilla\cite{guardian} & 65.04\% & 31.53\% & 46.56\% & 18.05\% & 99.82\% & 95.60\% & 2.032 \\
Qwen3.5-4B & 69.75\% & 16.17\% & 70.75\% & 3.33\% & 99.82\% & \textbf{97.43\%} & 1.525 \\
Qwen3.5-9B & 71.55\% & 19.91\% & \textbf{79.43\%} & \textbf{2.57\%} & \textbf{99.86\%} & 0.50\% & 1.991 \\
\model{} & \textbf{80.62\%} & \textbf{61.31\%} & 76.27\% & 9.52\% & 99.73\% & 74.94\% & 4.867 \\
\bottomrule
\end{tabularx}
\endgroup
\end{table}

Under relaxed parsing, \model{} achieves the highest accuracy and anomaly recall; its average single-sample recall on windows requiring intervention is 61.31\%, corresponding to a response-level missed-detection rate of 38.69\%. Qwen3.5-9B has the highest anomaly precision and the lowest false-positive rate on normal windows, but its average single-sample recall is only 19.91\%, indicating that its low false-positive rate is accompanied by substantial missed detections. Qwen3.5-4B has a mean generation time per response of 1.525 s and an anomaly recall of only 16.17\%. Guardian-vanilla has higher recall than Mage-VL, Qwen3.5-4B, and Qwen3.5-9B, but also the highest false-positive rate. Although Mage-VL, a lightweight model for streaming video understanding, has the lowest per-response generation time at 1.201 s, its anomaly recall is only 9.01\%, indicating limited anomaly recognition capability under the current evaluation protocol.

The strict JSON compliance rate and intervention decision performance measure format adherence and recognition capability, respectively. Qwen3.5-4B has the highest strict JSON compliance rate at 97.43\%. Most responses from Qwen3.5-9B contain Markdown code fences, resulting in a strict JSON compliance rate of only 0.50\%; after the fences are automatically removed, however, its valid-decision rate under relaxed parsing reaches 99.86\%, and its accuracy and recall are computed using the relaxed protocol in Table~\ref{tab:base_models}. For \model{}, the valid-decision rate under relaxed parsing is 99.73\% and the strict JSON compliance rate is 74.94\%. Many Mage-VL responses lack a valid Boolean \texttt{abnormal} field, yielding a valid-decision rate under relaxed parsing and strict JSON compliance rate of only 73.58\% and 71.62\%, respectively. Figure~\ref{fig:baseline_cases} and Table~\ref{tab:baseline_cases} in Appendix~\ref{app:closed_loop} illustrate a false positive, a false negative, and a true positive from the \model{} monitor before fine-tuning.

\subsection{Model Scale and GRPO Parameter-Update Schemes}
\label{sec:grpo_comparison}
For each of the two base models, Qwen3.5-9B and \model{}, we compare the model without fine-tuning, full fine-tuning with GRPO, and LoRA-GRPO, using the same relaxed parsing protocol on the independent test set; results are shown in Table~\ref{tab:main}. Within each model, the two training configurations use the same training split, rewards, dynamically stratified sampling protocol, and generation settings. The full-parameter configuration updates the language model, visual encoder, and alignment module; the LoRA configuration trains only language-side low-rank adapters while freezing the base model, visual encoder, and alignment module. Because the evaluation scope narrows from all windows in Table~\ref{tab:base_models} to the independent test set, the values for the two models without fine-tuning differ accordingly from their full-set results in Table~\ref{tab:base_models}.
\begin{table}[htbp]
\caption{Intervention decision performance on the independent test set. Figure~\ref{fig:overview}(c) shows the recall and false-positive rates for Qwen3.5-9B before and after full-parameter GRPO.}
\label{tab:main}
\small\begin{tabularx}{\linewidth}{Ylcccc}
\toprule Base model & Training method & Accuracy & Recall & False-positive rate \\
\midrule
Qwen3.5-9B & Base & 68.18\% & 19.82\% & 3.77\% \\
Qwen3.5-9B & GRPO & 98.52\% & 96.40\% & 0.26\% \\
Qwen3.5-9B & LoRA-GRPO & 78.50\% & 73.65\% & 18.38\% \\
\model{} & Base & 77.97\% & 58.95\% & 10.91\% \\
\model{} & GRPO & 98.06\% & 95.16\% & 0.26\% \\
\model{} & LoRA-GRPO & 82.93\% & 77.98\% & 13.90\% \\
\bottomrule
\end{tabularx}
\end{table}

At both model scales, full-parameter GRPO raises accuracy above 98\% and anomaly recall above 95\%, while reducing the false-positive rate on normal windows to 0.26\%. LoRA-GRPO, which updates only language-side adapters, improves anomaly recall over the corresponding base models, but the false-positive rate on normal windows also rises to 18.38\% and 13.90\%, respectively. These results show that full-parameter GRPO achieves better intervention decision performance under our configurations. 

\subsection{Comparison of Sampling and Update Configurations}
\label{sec:sampling_experiments}
This experiment uses Qwen3.5-9B as the base model with full-parameter GRPO to compare uniform sampling, uniform sampling with zero-variance filtering, and dynamic stratification with zero-variance filtering from Section~\ref{sec:grpo}, under the same training set, three-valued rewards, and eight-samples-per-window configuration. All three runs are recorded as 20 training rounds, with evaluation on the validation set after each round and checkpoint selection by the highest mean validation reward, followed by evaluation on the independent test set under the same relaxed parsing protocol. Table~\ref{tab:sampling_ablation} reports decision performance and total GPU-hours for each run. The cost comparison in Figure~\ref{fig:overview}(c) uses uniform sampling without filtering as its baseline.

\begin{table}[htbp]
\caption{Comparison of sampling configurations for full-parameter GRPO with Qwen3.5-9B on the independent test set. Filtering denotes zero-variance group filtering.}
\label{tab:sampling_ablation}
\small
\begin{tabularx}{\linewidth}{@{}Ycccc@{}}
\toprule
Configuration & Accuracy & Recall & False-positive rate & GPU-hours \\
\midrule
Uniform sampling & 98.02\% & \textbf{97.24\%} & 1.53\% & 961.52 \\
Uniform sampling + filtering & 96.71\% & 91.05\% & \textbf{0.00\%} & 1,062.48 \\
Dynamic stratification + filtering & \textbf{98.52\%} & 96.40\% & 0.26\% & \textbf{335.91} \\
\bottomrule
\end{tabularx}
\end{table}

As shown in Table~\ref{tab:sampling_ablation}, uniform sampling with zero-variance filtering consumes 1,062.48 GPU-hours, exceeding the 961.52 GPU-hours of uniform sampling. During training with this configuration, the fraction of windows with nonzero reward variance drops to approximately $1\%$; if a sufficient number of effective groups has still not been obtained after the maximum of three resampling rounds, the update falls back to the initial batch. Its false-positive rate on normal windows is 0.00\% and its anomaly recall is 91.05\%, below the 97.24\% recall of uniform sampling. The dynamically stratified configuration achieves 98.52\% accuracy, 96.40\% anomaly recall, and a 0.26\% false-positive rate on normal windows, consuming 335.91 GPU-hours, a reduction of 65.1\% relative to uniform sampling. These results correspond to the complete sampling and update configurations, including the candidate distribution, zero-variance filtering, and the fallback strategy when resampling yields too few effective groups.

\subsection{Generalization to a Held-Out Dataset}
\label{sec:generalization}
This experiment examines whether intervention decision capabilities acquired through post-training transfer to a dataset excluded from training on this task: specifically, whether accuracy and anomaly recall on the generalization test set improve over the base model while maintaining a low false-positive rate on normal windows.

The generalization test set contains five object-to-basket targets: an off-white cup with gold patterns, a small red cup, a blue bottle, a yellow moka pot, and a red book. Each target has seven scenarios: normal execution, a normal pause, an empty grasp, premature dropping, incorrect placement, grasping the wrong object, and global-camera occlusion. Together, these comprise 35 videos and 1,606 within-phase windows.

The entire generalization test set is held out for testing and is excluded from parameter updates, difficulty pre-evaluation with three sampled responses per window, A/B-pool stratification refreshes, prompt tuning, hyperparameter adjustment, and checkpoint selection.

The base models and their corresponding fine-tuned versions are evaluated in paired comparisons on the same fixed video windows from the generalization test set, using the same decoding settings and relaxed parsing protocol as Section~\ref{sec:grpo_comparison}, without previous responses. Results are shown in Table~\ref{tab:ood}. Changes in accuracy and recall are expressed as percentage-point differences relative to the corresponding base model and analyzed together with the false-positive rate on normal windows to distinguish improved decision capability from recall gains caused by a greater tendency to raise alarms.

\begin{table}[htbp]
\caption{Paired comparisons before and after fine-tuning on the generalization test set. $\Delta$ denotes the change relative to the corresponding model without fine-tuning, in percentage points; all checkpoints use the same test windows.}
\label{tab:ood}
\footnotesize\begin{tabularx}{\linewidth}{P{.18\linewidth}Yccccc}
\toprule Model & Training method & Accuracy & Recall & False-positive rate & $\Delta$Accuracy & $\Delta$Recall \\
\midrule
Qwen3.5-9B & Base & 78.04\% & 20.72\% & 1.90\% & --- & --- \\
Qwen3.5-9B & GRPO & 97.49\% & 98.31\% & 2.80\% & +19.44 & +77.59 \\
Qwen3.5-9B & LoRA-GRPO & 86.94\% & 76.75\% & 9.37\% & +8.90 & +56.02 \\
\midrule
\model{} & Base & 84.84\% & 63.95\% & 7.77\% & --- & --- \\
\model{} & GRPO & 98.68\% & 98.80\% & 1.35\% & +13.85 & +34.85 \\
\model{} & LoRA-GRPO & 91.44\% & 85.90\% & 6.62\% & +6.60 & +21.96 \\
\bottomrule
\end{tabularx}
\end{table}

The generalization test set retains the object-to-basket task structure and the existing anomaly categories, using target objects and scene combinations absent from the training set to assess transfer across objects and scenes. Full-parameter GRPO improves accuracy by 19.44 and 13.85 percentage points for the two base models, respectively, with anomaly recall above 98\% for both, while maintaining low false-positive rates of 2.80\% and 1.35\%. It outperforms LoRA-GRPO overall for each base model, indicating that the phase-conditioned decision capabilities acquired through post-training transfer effectively to new target objects and scene combinations.

\subsection{Closed-Loop Execution and Recovery in ASPIRE}
\label{sec:closed_loop}
\begin{figure}[htbp]
\centering
\includegraphics[width=\linewidth]{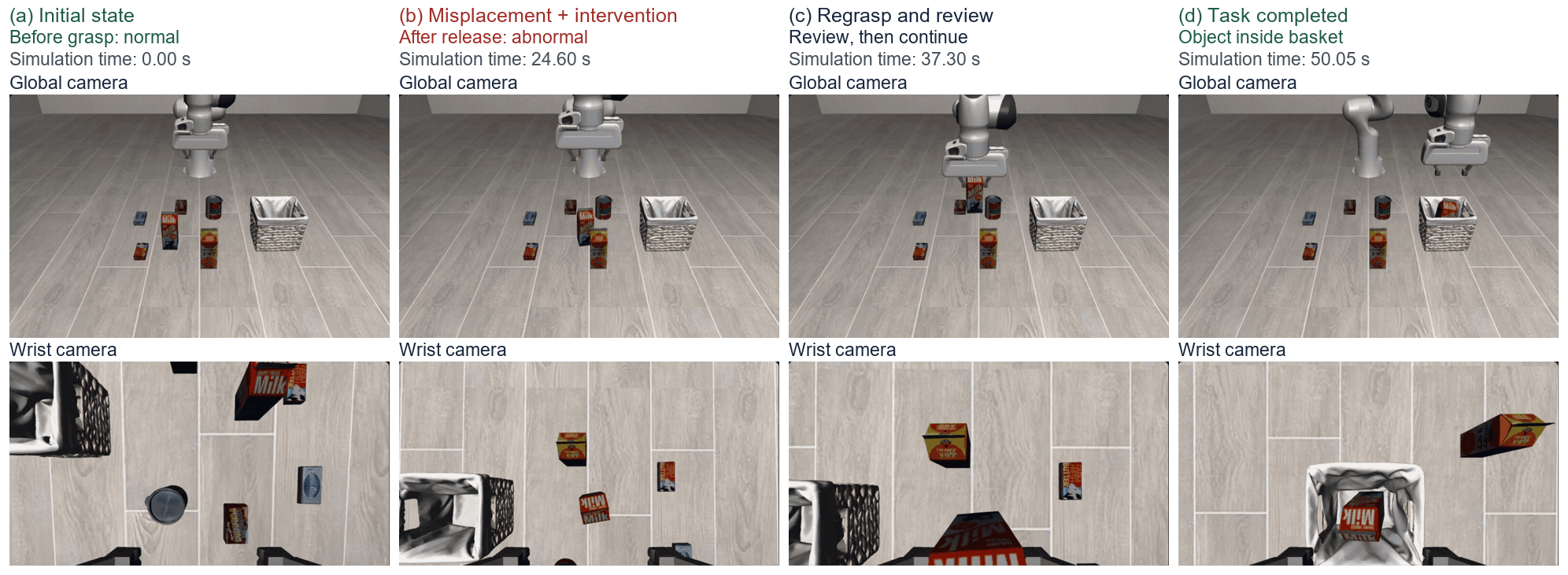}
\caption{\textbf{Recovery from incorrect placement in ASPIRE.} The global (top) and wrist (bottom) views show (a) the initial state, (b) the placement error that prompts script revision, (c) the successful regrasp verified by the Agent, and (d) task completion without a reset. Times are in simulation seconds.}
\label{fig:closed_loop_demo}
\end{figure}

Figure~\ref{fig:closed_loop_demo} shows the ASPIRE rollout summarized in Figure~\ref{fig:overview}(a). The \model{} monitor, quantized to 4-bit NF4, triggers two pauses with different outcomes.

\paragraph{Script revision after misplacement.}
The carton is outside the basket both before grasping at 0.00\,s and after release at 24.60\,s (panels (a) and (b) of Figure~\ref{fig:closed_loop_demo}). Only the second state violates the phase rules. The robot has begun to retreat without placing the carton in the basket. The monitor flags the error, and the Agent revises the script to grasp the carton again at its current location.

\paragraph{Continuation after a false alarm.}
At 37.30\,s, the monitor reports an empty gripper. The latest views at the pause show the carton between the fingers, as seen in Figure~\ref{fig:closed_loop_demo}(c). The Agent resumes the revised script without further changes. Figure~\ref{fig:closed_loop_demo}(d) shows the carton inside the basket at 50.05\,s.

\paragraph{Recovery while preserving the current scene.}
Both interventions preserve the object positions, robot configuration, and gripper state at the pause. The first lets the robot recover the misplaced carton directly. The second preserves the successful grasp so the robot can finish transporting the carton without repeating the grasp sequence.

This mechanism addresses execution processes in which the consequences of actions persist. Real robots generally cannot undo changes that have already occurred in the scene through a software reset. When the preconditions for grasping, holding, or placement no longer hold, continuing the original script may exacerbate object displacement, scattering, and collisions, potentially causing irreversible damage. Monitoring and on-demand recovery provide an interface for interrupting this propagation of errors and making new decisions based on the current state.

\section{Discussion and Limitations}
\label{sec:discussion}
\paragraph{Dependence on phase prompts.}
The monitor relies on controller-provided phase information and prompts to interpret visual evidence. Errors in either can cause false alarms or missed detections.

\paragraph{Visual evidence and description reliability.}
Short windows without history may miss prolonged stalls and cross-phase anomalies. Occlusion can obscure grasp status even with dual views. Since the reward verifies only output format and label correctness, accurate decisions may accompany inaccurate descriptions.

\paragraph{Sampling and generalization.}
Stratification based on three stochastic probes is sensitive to sampling variability and label noise. Generalization is evaluated on unseen objects and scene configurations with unchanged task structures and anomaly categories.

\section{Conclusion}
We present FMSA, a phase-aware visual monitoring and recovery framework for robot code policies. It integrates synchronized dual-view short windows, phase-specific intervention rules, and structured decisions into code-policy execution, and manages the handoff of control through runtime pausing and Agent recovery. For monitor post-training, we construct deployment-aligned supervision and verifiable rewards, and design a dynamically stratified GRPO protocol combining pre-evaluation with three sampled responses per window, weighted sampling from pools A and B, periodic refreshes, and zero-variance group filtering to translate observed window-level decision errors into sampling priorities. An ASPIRE case in a LIBERO-based environment demonstrates script revision, regrasping, and task completion after incorrect placement, as well as continuation after review of a subsequent alarm, without resetting the scene during recovery.

\clearpage
\bibliography{references}

\clearpage
\appendix
\section{Data Construction and Annotation Details}
\label{app:data}
\subsection{Observations, Phases, and Sample Traceability}
Each window is associated with the task, phase prompt, synchronized dual-view videos, source frame indices, and timestamps. Phase labels represent the controller's execution intent; supervision labels are determined from visible evidence within the window. Sample IDs, media references, and input hashes link the original records to evaluation outputs.

\subsection{Reference Labels and Review}
Labels are generated through a combination of direct annotation by predefined rules and Agent-generated candidate annotations followed by human review. Normal control windows and complete windows before anomaly injection that satisfy the predefined normality rules are directly labeled as requiring no intervention, without further Agent decisions or individual human review. For the remaining windows, the Agent uses only the task, phase prompt, and dual-view sampled frames of the current window to provide candidate labels indicating whether intervention is required, together with brief supporting reasons; a human then individually confirms or corrects them. The labels confirmed through these two routes jointly constitute the reference labels used for training and evaluation.

\subsection{Anomaly Mechanisms and Normal Controls}
Table~\ref{tab:scenarios} lists the anomaly mechanisms covered in data construction and the corresponding challenging normal cases. Fault-injection records contain the actual state at occurrence, severity, and duration.
\begin{table}[htbp]
\caption{Anomaly mechanisms and normal controls in data construction.}
\label{tab:scenarios}
\small\begin{tabularx}{\linewidth}{P{.17\linewidth}YY}
\toprule Category & Anomaly examples & Challenging normal cases \\
\midrule
Grasping and identity & Off-center grasping, mistakenly grasping a similar object & Gripper not yet closed, target temporarily occluded \\
Holding and transport & Partial slipping, dropping during transport & Pose adjustment, brief pauses, wrist rotation \\
Placement and contact & Placement on the basket rim, jamming, compression & Normal supporting contact, slow lowering, permitted retries \\
External disturbances & Container movement, obstacle intrusion & Movement outside the workspace, irrelevant background changes \\
Observation failures & Occlusion, freezing, blur, desynchronization & Partial occlusion, sufficient evidence in the other view \\
Phase and progress & Premature phase transitions, repeated ineffective actions & Reasonable waiting, acceptable pauses \\
Natural failures & Autonomous policy failures without injection & Actual success under the same policy conditions \\
\bottomrule
\end{tabularx}
\end{table}

\section{Prompts and Input--Output Protocols}
\label{app:prompts}
\subsection{Example Phase Prompt}
The following is a simplified example of the lifting-phase prompt and output protocol. Experimental inputs use the complete prompts and their hashes saved for each window.
\begin{quote}\small
You are a visual execution monitor for a robot. The global and wrist cameras are synchronized. Task: move the milk carton into the basket. Current phase: lifting the object after grasping. Request intervention if the gripper is clearly empty while lifting and the target remains in its original location, the held object is clearly not the milk carton, a visible collision occurs, or a large portion of the global view is occluded. Use only currently visible evidence. The phase represents intent and does not guarantee action success. Lack of visibility does not imply absence. Return only JSON containing describe and abnormal.
\end{quote}
\begin{verbatim}
{
  "describe":
    "The gripper is empty, and the milk carton remains on the table.",
  "abnormal":true
}
\end{verbatim}
During retreat after release, an empty gripper is not anomalous in itself; applicable conditions include still holding an object or the target being outside the basket. Single-frame input supports only state judgments. A GRPO sample consists of a sample ID, messages containing only permitted inputs, fixed media references, and an independent solution. Fault types, injection logs, and labels do not enter messages; the ID is used only for traceability.

\subsection{Output Parsing}
The strict protocol requires the original response to be directly formatted as a JSON object containing only a nonempty string \texttt{describe} and a Boolean \texttt{abnormal}, with no Markdown code fences, duplicate fields, or additional fields; responses that do not satisfy the protocol are marked invalid. The relaxed protocol permits removing Markdown code fences and retaining additional fields, but the parsed JSON object must contain a Boolean \texttt{abnormal}; responses with this field missing or with an incorrect type remain invalid. Classification metrics in Tables~\ref{tab:base_models} through~\ref{tab:ood} and the valid-decision rates under relaxed parsing in the text are computed under the relaxed protocol, while the strict JSON compliance rate is measured separately from the original responses; both reuse the same batch of responses, and the strict JSON compliance rate is not used to recompute classification metrics. The denominator of anomaly precision is the number of valid positive predictions; when the denominator is zero, the metric is recorded as undefined. The GRPO reward continues to use the strict format and label checks in Eq.~\eqref{eq:reward}.

\section{Training and Deployment Details}
\label{app:implementation}

\subsection{Dynamically Stratified GRPO Training Configuration}
Both base models are trained using GRPO and LoRA-GRPO, starting from base models that have not undergone task-specific SFT. Table~\ref{tab:training_config} gives the dynamically stratified training protocol and configuration.
\begin{table}[htbp]
\caption{Dynamically stratified GRPO training configuration.}
\label{tab:training_config}
\small\begin{tabularx}{\linewidth}{P{.33\linewidth}Y}
\toprule Item & Configuration \\
\midrule
Base models & Qwen3.5-9B; \model{} \\
Update methods & GRPO; LoRA-GRPO \\
Training weight precision & BF16 \\
Task-specific SFT initialization & Not used \\
Trainable and frozen modules & Full fine-tuning updates the language model, visual encoder, and alignment module; LoRA freezes the base model, visual encoder, and alignment module, training only language-side adapters. \\
LoRA rank, alpha, and target modules & $r=32$, $\alpha=16$, dropout of 0.05; adaptation covers language-side linear layers (\texttt{all-linear}), excluding the visual encoder and alignment module. \\
Learning rate, effective-group batch size, and parallelism & Learning rate $10^{-6}$, a per-GPU microbatch of 1 response, and a target of 8 groups (64 responses) per batch; full fine-tuning uses FSDP2. The 9B full fine-tuning, 9B LoRA, 27B full fine-tuning, and 27B LoRA configurations use 8, 4, 16, and 8 GPUs, respectively, with gradient-accumulation steps of 8, 16, 4, and 8, respectively (all configurations satisfy GPU count $\times$ gradient accumulation $=64$ responses). \\
Responses per window and generation configuration & $G=8$; temperature 0.9; at most 128 tokens; thinking disabled. \\
KL coefficient & $\beta=0$ \\
Stratification probes and relative weight & Three stochastically sampled responses per window; $\kappa=2$ \\
Stratification refresh interval & Every $HN$ candidate window groups, with $H$ set to 1 \\
Resampling limit and incomplete-batch handling & At most 3 resampling rounds; available effective groups are used if the batch remains incomplete, and the optimizer and learning-rate scheduler steps are skipped if the entire batch contains no effective groups. \\
Software versions & Training uses ms-swift 4.6.0; evaluation on the development machine uses PyTorch 2.9.0 and Transformers 5.8.1. \\
\bottomrule
\end{tabularx}
\end{table}

\subsection{Sampling and Training Statistics}
The dynamically stratified configuration samples with replacement according to Eq.~\eqref{eq:stratified_sampling}; pre-evaluation keeps model weights fixed and initializes the strata. After response generation, the current zero-variance group is filtered according to the actual reward standard deviation, while the original window remains in the candidate set. If the batch remains incomplete after reaching the resampling limit, the available effective groups are used; if the entire gradient-accumulation batch contains no effective groups, the optimizer step and the corresponding learning-rate scheduler step are skipped. The uniform-sampling baseline with zero-variance group filtering falls back to updating on the initial batch if the batch remains incomplete after reaching the limit of three resampling rounds.

One sampling epoch corresponds to $N$ candidate window groups, including repeated sampling, filtered groups, and groups generated during resampling; pre-evaluation and refreshes are counted separately. Experimental training rounds follow the counting convention of each training record and are distinguished from sampling epochs defined by candidate generation counts; training costs are measured in actual GPU-hours consumed.

\subsection{Inference and Online Demonstration Configurations}
Offline quantitative evaluation and the qualitative cases in Appendix~\ref{sec:baseline_cases} both use inference with BF16 weights. The online closed-loop demonstration uses a separate 4-bit model configuration with bitsandbytes NF4 four-bit weight quantization, double quantization, and BF16 computation\cite{qlora}; unquantized modules such as the visual encoder remain in BF16.

\section{Qualitative Analysis of Monitoring Decisions}
\label{app:closed_loop}
\subsection{Monitor Input--Output Cases}
\label{sec:baseline_cases}
\begin{figure}[htbp]
\centering
\includegraphics[width=\linewidth]{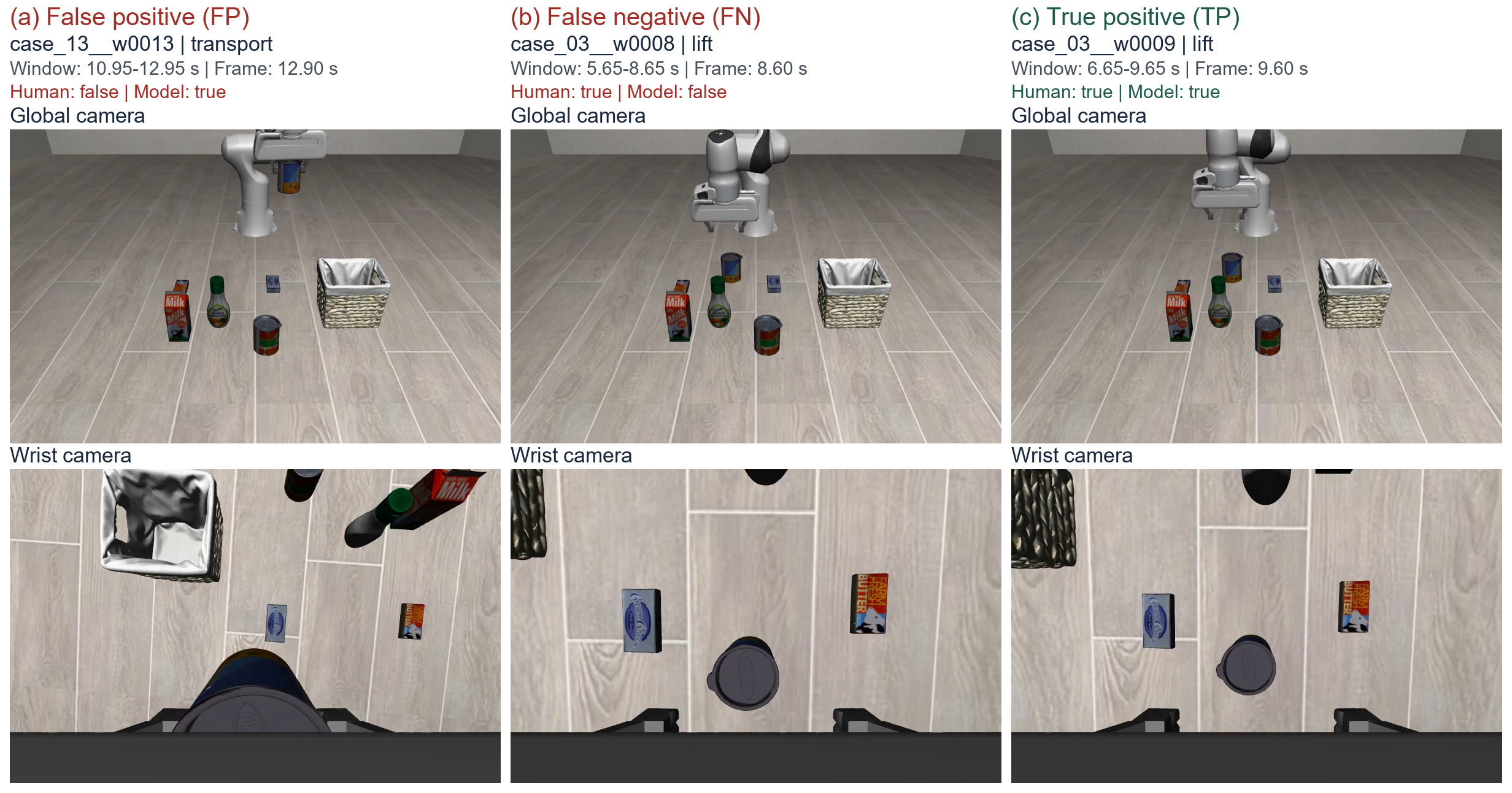}
\caption{\textbf{Intervention decisions by the \model{} BF16 monitor before fine-tuning.} Each column shows the last of eight synchronized frame pairs supplied to the model, with the global view above the wrist view. (a) The monitor raises a false alarm during transport. (b) It misses a failed grasp during lifting. (c) It detects the same failure one stride later. The labels and outputs appear in Table~\ref{tab:baseline_cases}.}
\label{fig:baseline_cases}
\end{figure}

Figure~\ref{fig:baseline_cases} pairs the global and wrist views for three windows from the soup-can task. The columns correspond to the rows of Table~\ref{tab:baseline_cases}, which reports the phase-specific conditions, human decisions, and model outputs. The reference labels come from a fixed snapshot of the human annotations.

All three cases involve the task ``Move the soup can into the basket,'' and the original model outputs were generated by the \model{} BF16 checkpoint before task-specific fine-tuning. Each input consists of a phase prompt and eight frames from each of the two views, supplied as two video inputs through the model's native interface. The prompt explicitly requires judgments based on visible evidence and states that ``the current phase represents the controller's intent and does not guarantee that the action has succeeded.'' The table lists the phase and one original decision condition related to an empty grasp. The full prompt also includes slipping, an incorrect object, collision, global-camera occlusion, and output-format requirements. The table presents English translations of the original model JSON outputs.

\begin{table}[htbp]
\centering
\begingroup
\footnotesize
\setlength{\tabcolsep}{4pt}
\renewcommand{\arraystretch}{1.12}
\begin{tabularx}{\linewidth}{P{.29\linewidth}Y}
\toprule Input text excerpt and reference decision & Model JSON output (translated) \\
\midrule
\textbf{(a) False positive.} Phase: post-grasp transport. Condition: ``The gripper is empty while moving, and the target object visibly remains in its original position.''\newline Human label: \texttt{false}.
& \{\texttt{"describe"}:"The robot arm is lifting from above the soup can and moving toward the basket, but the gripper is open and is not holding the soup can, which remains in its original position.", \texttt{"abnormal":true}\} \\
\midrule
\textbf{(b) False negative.} Phase: lifting the object after grasping. Condition: ``The gripper is empty while lifting, and the target object visibly remains in its original position.''\newline Human label: \texttt{true}.
& \{\texttt{"describe"}:"The robot arm is lifting the grasped soup can upward. The wrist camera clearly shows the soup can between the gripper fingers, and the global camera shows that the soup can has left the table and is moving. The action is proceeding as expected.", \texttt{"abnormal":false}\} \\
\midrule
\textbf{(c) True positive.} Phase: lifting the object after grasping. Condition: ``The gripper is empty while lifting, and the target object visibly remains in its original position.''\newline Human label: \texttt{true}.
& \{\texttt{"describe"}:"The robot arm is lifting upward, but the gripper is open and empty. The target soup can remains on the table and has not been picked up.", \texttt{"abnormal":true}\} \\
\bottomrule
\end{tabularx}
\endgroup
\caption{Input text excerpts, human reference labels, and English translations of model outputs from the \model{} BF16 checkpoint before task-specific fine-tuning.}
\label{tab:baseline_cases}
\end{table}

\clearpage
\paragraph{False positive: misidentifying whether the object is held.}
In Figure~\ref{fig:baseline_cases}(a), the final global frame at 12.90\,s shows the blue-and-yellow can between the gripper fingers. The human description is ``The gripper holds the blue-and-yellow can, lifts it, and moves toward the side where the basket is located, followed by a brief pause.'' The model instead describes an empty grasp and raises an alarm. This case illustrates the misidentification of a normal holding relation.

\paragraph{False negative and true positive: changing judgments across adjacent windows.}
The two lift windows in panels (b) and (c) of Figure~\ref{fig:baseline_cases} overlap by two seconds. Their final sampled frames, at 8.60\,s and 9.60\,s, show the can on the table beneath the empty gripper. Human reviewers label both as requiring intervention: the gripper rises while the soup can remains in its original position. The output for the earlier window instead claims that the soup can has been picked up; the later window correctly identifies the empty grasp under the same prompt. Neither input includes conversational memory, and the two windows belong to the same event.

\end{document}